\pdfoutput=1
\documentclass[10pt,a4paper]{article}
\usepackage{hyff_report}
\renewcommand{\today}{2026-12-03 (V1.5)}
\newcommand{\sA}{Presto\xspace}
\newcommand{\sB}{Vivace\xspace}
\newcommand{\sC}{Moderato\xspace}
\newcommand{\sD}{Andante\xspace}
\newcommand{\sE}{Largo\xspace}
\newcommand{\mF}{\mbox{Mat-Flash-V1.5}\xspace}
\newcommand{\mP}{\mbox{Mat-Pro-V1.5}\xspace}
\newcommand{\oF}{\mbox{Mol-Flash-V1.5}\xspace}
\newcommand{\oP}{\mbox{Mol-Pro-V1.5}\xspace}
\newcommand{\meVA}{meV/\AA\xspace}
\newcommand{\meVat}{meV/atom\xspace}
\newcommand{\drift}{meV\,atom$^{-1}$\,ns$^{-1}$\xspace}
\newcommand{\figfile}[2]{\IfFileExists{figures/#1}{\includegraphics[#2]{figures/#1}}{\fbox{\parbox{0.9\linewidth}{\centering missing figure: \detokenize{#1}}}}}
\newcommand{\grouprow}[3]{\multicolumn{6}{@{}l}{\rule{0pt}{2.6ex}\textit{#1}} & \textit{#2} & \textit{#3}\\[1pt]}
\title{HyFF: Atomic Foundation Models\\ on the Speed--Accuracy Frontier}
\author{Zihan Wang}
\newcommand{\HyFFAffiliation}{Hyra Team, Tencent Hunyuan}
\begin{document}
\maketitle

\begin{abstract}
Atomic foundation models trained on large density-functional-theory (DFT) datasets now approach DFT accuracy across molecules and materials, but their cost per molecular-dynamics (MD) step limits the time and length scales they reach. HyFF is a family of atomic foundation models, developed and trained by Hyra 2.0, the research agent built by our team, to reach each level of accuracy at a low cost per step. HyFF V1 comprised five molecular models trained on OMol25, Presto, Vivace, Moderato, Andante and Largo. HyFF V1.5 adds four models in two new tiers, the sub-millisecond Flash tier (\oF, \mF) and the 24.4M-parameter Pro tier (\oP, \mP), each with one model for molecules (OMol25) and one for inorganic materials (OMat24, MPtrj, sAlex, MDR phonon). The seven molecular models take 0.52 to 123\,ms per MD step for 2,586 solvated atoms on one NVIDIA H20. All models follow three design rules---few edges, light edges and capacity on atoms---realised in two architectures: a Cartesian equivariant network with block-specific cutoffs and element-specific atom updates (V1 and Flash), and a compact spherical-harmonic network with narrow edge messages and a spherical-grid feed-forward network (Pro). On all 2.76 million OMol25 validation structures, HyFF models form the entire speed--accuracy Pareto frontier for forces and for energies among 23 models: \oF is faster than the fastest published baseline at 2.7$\times$ lower force error, Andante matches the force error of \mbox{UMA-S-1.2} at 29$\times$ lower cost, and \oP reaches 4.57\,\meVA and 0.357\,\meVat at 15$\times$ the speed of DPA4-Pro, the most accurate baseline. On the Matbench Discovery leaderboard as of 3~December~2026, \mP ranks first overall with a combined performance score of 0.938 at 76$\times$ the Si-2048 MD speed of DPA-4.1-Max-OAM-PFT, and reproduces PBE elastic moduli of six cubic crystals to 2.1\,GPa; \mF is the fastest model on the leaderboard's 17-system DynaMat MD benchmark. HyFF runs 100\,ns of a 58,560-atom membrane protein system, keeps protein--ligand hydrogen bonds that a classical force field loses, and follows bond rearrangement inside an enzyme. Code and model weights are available at \url{https://github.com/Tencent-Hunyuan/Hyra-results/tree/main/AI4Science/hyff}.
\end{abstract}

\section{Introduction}

Atomic foundation models for molecular and materials simulation are interatomic potentials trained once on large quantum-chemistry or solid-state DFT datasets that span organic molecules, biomolecules, electrolytes, metal complexes and inorganic solids, and then applied without per-system refitting \citep{omol25, omat24, uma, dpa4}. Their accuracy now approaches that of the underlying DFT calculations, but the most accurate of them need hundreds of milliseconds to several seconds per MD step for a few thousand atoms, so that a nanosecond of a solvated protein or a crystal supercell takes days to weeks. Compact models, at the other end, run at the speed of empirical potentials but give up most of that accuracy \citep{dpa4c}. Between these extremes, a user who needs a given accuracy often pays far more per step than that accuracy requires.

HyFF is designed to reach each level of accuracy at a low cost per step; its models were developed and trained by Hyra 2.0, the research agent built by our team. The speed comes from where the network spends its arithmetic. In a message-passing potential most of the work is done on edges, the neighbour pairs within a cutoff, and an atom in condensed phase has about 17 neighbours within 3.5\,\AA{} but more than 200 within 8\,\AA. HyFF keeps edges \emph{few} and \emph{light} and places its capacity on \emph{atoms}, where it is evaluated once rather than once per neighbour. Two architectures follow these rules. The Cartesian architecture gives each interaction block its own cutoff and updates every atom with a network specific to its element. The first release, HyFF V1, used it for five molecular models trained on OMol25 \citep{omol25} and named after musical tempo markings, from the fastest to the most deliberate (\sA, \sB, \sC, \sD, \sE). HyFF V1.5 adds two tiers, each with a molecular model trained on OMol25 and a materials model trained on inorganic crystals: the \textbf{Flash} tier (\oF, \mF), the lightest form of the Cartesian architecture, and the \textbf{Pro} tier (\oP, \mP), dense 24.4M-parameter spherical-harmonic networks that pass narrow messages in the frame of each bond and spend their capacity on per-atom updates. All nine models are distributed in one package and run on one inference engine built for single-GPU MD throughput.

\begin{figure}[tbp]
  \centering
  \figfile{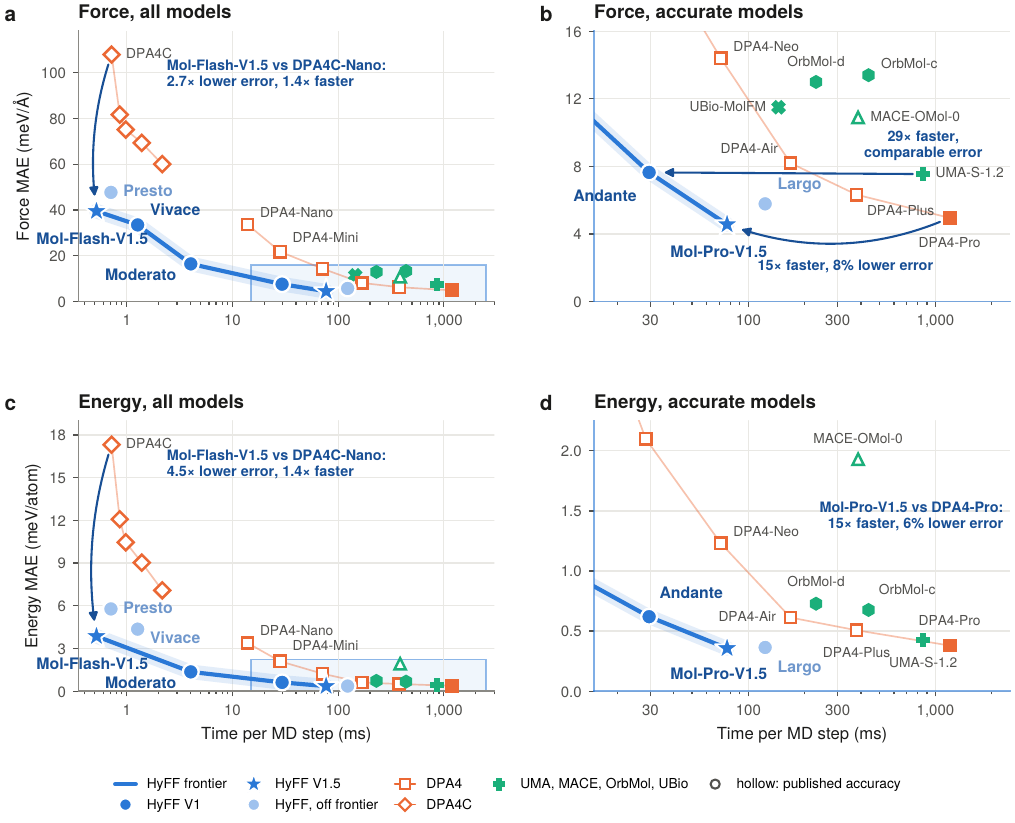}{width=\linewidth}
  \caption{\textbf{HyFF forms the speed--accuracy frontier of OMol25.} Force MAE (a,\,b) and energy MAE per atom (c,\,d) on the full validation set (2,762,021 structures) against the time of one MD step for 2,586 solvated atoms on one NVIDIA H20. Panels b and d enlarge the accurate region shaded in a and c. Circles: HyFF V1; stars: HyFF V1.5. The blue line joins the Pareto-optimal models; every one of them is a HyFF model. The V1 models \sA and \sE (light blue) are dominated by \oF and \oP. Hollow markers: published accuracy; filled markers: our evaluation. All times are our measurements in each model's fastest supported configuration (Section~\ref{sec:protocol}). UBio-MolFM has no energy score.}
  \label{fig:hero}
\end{figure}

Our main results are the following.
\begin{itemize}
  \item \textbf{The complete molecular frontier.} On the full OMol25 validation set (2,762,021 structures) and a 2,586-atom solvated MD benchmark, HyFF V1 and V1.5 models together form the entire speed--accuracy Pareto frontier for forces and for energies among all 23 models scored (Figure~\ref{fig:hero}). \oF (0.518\,ms per step) is faster than DPA4C-Nano at 2.7$\times$ lower force error; \sD matches the force error of UMA-S-1.2 at 29$\times$ lower cost; and \oP reaches the lowest errors of all models, 4.57\,\meVA and 0.357\,\meVat, at 15$\times$ the speed of DPA4-Pro.
  \item \textbf{Materials discovery and crystal mechanics.} The V1.5 materials models are the first HyFF models for crystals. On the Matbench Discovery leaderboard as of 3~December~2026, \mP ranks first overall with a combined performance score (CPS) of 0.938, on par with DPA-4.1-Max-OAM-PFT (99M parameters), while running MD 76$\times$ faster on Si-2048 (and over 13$\times$ faster on the leaderboard's 17-system DynaMat MD benchmark), and reproduces PBE bulk and elastic moduli of six cubic crystals to 2.07\,GPa. \mF reaches CPS 0.792 at 0.398\,ms per step for 2,048 atoms, 2.2$\times$ faster than DPA-4.1C-Air-OAM, and is the fastest model on the leaderboard's DynaMat MD benchmark.
  \item \textbf{Stable, large-scale MD.} All models conserve energy in long NVE runs, and HyFF runs unbiased 100\,ns simulations of protein--membrane systems with 58,560 atoms, follows reactions in a 46,282-atom enzyme, and scales to 103,440 atoms on one node.
\end{itemize}

\section{The HyFF family}
\label{sec:model}

\subsection{Overview}

Table~\ref{tab:family} lists the nine models by release. The V1 models \sA and \sE are dominated by \oF and \oP but remain available, because the applications in Section~\ref{sec:apps} were run with the V1 models and because \sE supports multi-GPU MD. For long simulations of large biomolecular systems, \oF and \sB take about a millisecond or less per step for thousands of atoms; \sC and \sD lower the force error to 16.5 and 7.65\,\meVA at 4 and 30\,ms per step; and \oP is the most accurate model. For crystals, \mF is meant for large-scale MD and \mP for structure relaxation, stability, phonons and elasticity.

\begin{table}[tbp]
\centering\small
\caption{\textbf{The HyFF model family.} HyFF V1 comprises the five tempo-named molecular models; HyFF V1.5 adds the Flash and Pro tiers for molecules and materials. Active parameters are those used per atom. MD times are for one step on one NVIDIA H20 (molecules: 2,586 solvated atoms; materials: 2,048-atom silicon supercell). Molecular accuracy is the force MAE (\meVA) and energy MAE (\meVat) on the full OMol25 validation set; materials accuracy is the Matbench Discovery leaderboard CPS and unique-prototype F1 (Section~\ref{sec:matbench}). EFM: edge-frame mixing; QEq: charge equilibration.}
\label{tab:family}
\setlength{\tabcolsep}{3.0pt}\footnotesize
\begin{tabular}{@{}l l c r r r r r@{}}
\toprule
Model & Architecture & Cutoffs (\AA) & Params & \makecell[r]{Active\\ per atom} & \makecell[r]{ms per\\ step} & \multicolumn{2}{c@{}}{Accuracy} \\
\midrule
\grouprow{HyFF V1: molecules (OMol25)}{Force}{Energy}
\sA & Cartesian, 2 blocks & 3.5--4.5 & 2.31\,M & 0.05\,M & 0.71 & 47.7 & 5.78 \\
\sB & Cartesian, 3 blocks & 3.5--4.5 & 6.66\,M & 0.16\,M & 1.27 & 33.5 & 4.36 \\
\sC & Cartesian, 4 blocks & 3.5--8.0 & 34.8\,M & 0.83\,M & 4.04 & 16.5 & 1.36 \\
\sD & Cartesian, 5 blocks, EFM & 3.5--8.0 & 175\,M & 5.0\,M & 29.5 & 7.65 & 0.620 \\
\sE & Cartesian, 5 blocks, EFM, charge and spin & 3.5--8.0 & 1,202\,M & 34\,M & 123 & 5.79 & 0.364 \\
\grouprow{HyFF V1.5: molecules (OMol25)}{Force}{Energy}
\rowcolor{rowtint}\oF & Flash: Cartesian, 4 blocks & 2.6--5.0 & 3.69\,M & 0.19\,M & 0.518 & 39.5 & 3.86 \\
\rowcolor{rowtint}\oP & Pro, 6 layers, QEq, dipoles, dispersion & 6.0 & 24.4\,M & 24.4\,M & 77.0 & \textbf{4.57} & \textbf{0.357} \\
\grouprow{HyFF V1.5: materials (OMat24, MPtrj, sAlex, MDR)}{CPS}{F1}
\rowcolor{rowtint}\mF & Flash: Cartesian, 4 blocks, ZBL & 3.5--6.0 & 2.97\,M & 0.19\,M & 0.398 & 0.792 & 0.843 \\
\rowcolor{rowtint}\mP & Pro, 6 layers, QEq, Ewald & 6.0 & 24.4\,M & 24.4\,M & 42.0 & \textbf{0.938} & \textbf{0.941} \\
\bottomrule
\end{tabular}
\end{table}

\subsection{Design principles}
\label{sec:principles}

\begin{figure}[tbp]
  \centering
  \figfile{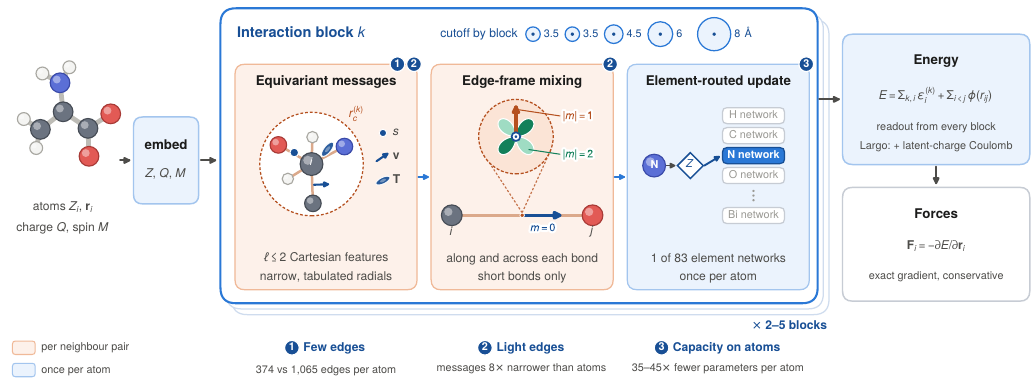}{width=\linewidth}
  \caption{\textbf{Architecture of the Cartesian models}: HyFF V1 (\sA--\sE) and the HyFF V1.5 Flash models (\oF, \mF). Atoms, total charge and spin are embedded and passed through two to five interaction blocks whose cutoffs grow with depth. In each block, equivariant messages carry scalar ($s$), vector ($\mathbf{v}$) and rank-2 tensor ($\mathbf{T}$) features from every neighbour $j$ within the block cutoff to atom $i$; in \sD and \sE, edge-frame mixing then splits the features of each short bond into components along the bond ($m=0$) and across it ($|m|=1,2$) and mixes them; finally each atom is updated by the network of its own element. Warm stages do work for every neighbour pair, blue stages once per atom. The energy is read out from every block and the forces are its exact gradient. Below the block, the three design principles with their numbers for \sD on the 2,586-atom benchmark system.}
  \label{fig:arch}
\end{figure}

The cost of a message-passing potential is dominated by work on edges, because every operation applied to a neighbour pair is repeated for each of the tens to hundreds of neighbours of every atom, whereas work on atoms is done once. HyFF follows three rules that move work from edges to atoms. We state them with the numbers of the V1 models (Figure~\ref{fig:arch}) and then describe how the V1.5 Pro models apply them.

\paragraph{Few edges.} The number of neighbours grows with the cube of the cutoff: in the benchmark system an atom has on average 16.8 neighbours within 3.5\,\AA, 37.6 within 4.5\,\AA, 89.3 within 6\,\AA{} and 213 within 8\,\AA. Each Cartesian block therefore uses its own cutoff, short in the first blocks, where features are refined from local bonding, and long only in the last blocks, which collect an environment that the earlier blocks have already summarised. The receptive field still grows to the sum of the cutoffs, 25.5\,\AA{} for \sD and \sE, but one force call visits 374 edges per atom instead of the 1,065 required by an 8\,\AA{} cutoff in all five blocks; \sA visits 54 edges per atom and \sB 71.

\paragraph{Light edges.} The operations that remain on edges are kept narrow. Messages carry four to eight times fewer channels than the atom features they update, and their radial filters are smooth functions of distance alone that the inference engine reads from precomputed tables. The most expensive edge operation, edge-frame mixing in \sD and \sE, is applied only to bonds shorter than 3.5\,\AA, which visits 67 edges per atom instead of the 161 that the block cutoffs would give.

\paragraph{Capacity on atoms.} The capacity freed on edges is spent on atom updates. The Cartesian models use a separate update network for each element, so that the update for a carbon atom never shares its parameters with those of a metal. In \sA--\sE these networks hold 89--98\% of all parameters, but each atom evaluates only one of them: \sE holds 1.2\,billion parameters and uses 34\,million per atom. From \sA to \sE the parameter count rises 520-fold, the time per step 173-fold, and the force error falls 8.2-fold.

\paragraph{The same rules in the V1.5 Pro models.} The Pro models use one 6\,\AA{} cutoff but make each edge light: an edge message holds 24 angular components of 32 channels (768 numbers), whereas an atom carries 36 components of 160 channels plus 384 scalars (6,144 numbers). The nonlinear capacity, a gated scalar network and a feed-forward network on a spherical grid, acts once per atom.

\subsection{Cartesian models: HyFF V1 and V1.5 Flash}
\label{sec:cartesian}

\paragraph{Features and inputs.} Atom $i$ carries $H$ scalar channels $s_i$, $T$ vector channels $\mathbf{v}_i$ and $T$ symmetric traceless rank-2 tensor channels $\mathbf{T}_i$, the irreducible Cartesian representations of degree $\ell=0$, 1 and 2. Working with Cartesian vectors and tensors, as in PaiNN \citep{painn} and TensorNet \citep{tensornet}, avoids spherical-harmonic expansions and Clebsch--Gordan products while retaining the angular resolution that $\ell=2$ equivariant models such as NequIP and MACE have shown to be important \citep{nequip, mace}. Because the network uses only polar vectors, it is equivariant under rotations and reflections. The initial scalar features embed the element and, linearly, the total charge and spin excess per atom, $Q/N$ and $(M-1)/N$, so that one model covers neutral, charged and open-shell systems in the manner of UMA and SpookyNet \citep{uma, spookynet}.

\paragraph{Message passing.} Each block $k$ uses the neighbours within its own cutoff $r_c^{(k)}$. Pair distances are expanded in Gaussian radial functions \citep{schnet} with a cosine envelope, and a smooth switch over the last 0.6--1\,\AA{} lets energies and forces vary continuously when neighbours cross a cutoff. A message from atom $j$ to atom $i$ combines the sender features, projected to the narrow edge channels, with the bond direction $\hat{\mathbf{u}}_{ij}$ and its traceless square $\mathcal{Q}(\hat{\mathbf{u}}_{ij})$ through seven paths that keep the degree of the sender feature or change it by contraction or product with the bond direction: $s_j$; $\mathbf{v}_j$, $s_j\hat{\mathbf{u}}_{ij}$ and $\mathbf{T}_j\hat{\mathbf{u}}_{ij}$ for vectors; and $\mathbf{T}_j$, $s_j\mathcal{Q}(\hat{\mathbf{u}}_{ij})$ and the symmetric traceless part of $\mathbf{v}_j\otimes\hat{\mathbf{u}}_{ij}$ for tensors. The contractions $\mathbf{v}_j\!\cdot\!\hat{\mathbf{u}}_{ij}$ and $\hat{\mathbf{u}}_{ij}^{\top}\mathbf{T}_j\hat{\mathbf{u}}_{ij}$ feed back into the scalar message. The weight of each path is the product of a learned function of the sender's scalars and a learned radial function, a continuous filter in the sense of SchNet \citep{schnet} extended to $\ell\le2$.

\paragraph{Element-routed atom updates.} After aggregation, each atom computes rotation invariants of its vector and tensor features, the norms $|\mathbf{v}|$ and $|\mathbf{T}|$ and the higher invariants $\operatorname{tr}(\mathbf{T}^3)$, $\mathbf{v}^{\top}\mathbf{T}\mathbf{v}$ and $|\mathbf{T}\mathbf{v}|^2$. Together with the normalised scalars they enter an update network that returns a scalar update and gates for the vector and tensor channels, in the gated style of PaiNN and NequIP \citep{painn, nequip}. The update network is element-specific: the model holds one copy per element and evaluates, for every atom, the copy that matches its element. This carries the element networks of Behler--Parrinello potentials, ANI and Deep Potential \citep{bpnn, ani, deepmd} into a message-passing model. It resembles a mixture of experts with fixed routing, but the routing is per atom and needs no gating network, unlike the mixture of linear experts in UMA \citep{uma}, which is selected per system.

\paragraph{Edge-frame mixing.} \sD and \sE add edge-frame mixing (EFM) to their first four blocks, following the SO(2) edge convolutions of eSCN \citep{so2} and DPA4 \citep{dpa4}. In a frame aligned with a bond, equivariant features separate into components of definite azimuthal order $m$, which can be mixed by ordinary dense layers. HyFF computes this decomposition directly in Cartesian form with the projector $\mathbf{P}=\mathbf{I}-\hat{\mathbf{u}}\hat{\mathbf{u}}^{\top}$:
\begin{equation*}
m=0:\;\; s,\;\; \hat{\mathbf{u}}\!\cdot\!\mathbf{v},\;\; \sqrt{\tfrac32}\,\hat{\mathbf{u}}^{\top}\mathbf{T}\hat{\mathbf{u}}; \quad
|m|=1:\;\; \mathbf{P}\mathbf{v},\;\; \sqrt{2}\,\mathbf{P}\mathbf{T}\hat{\mathbf{u}}; \quad
|m|=2:\;\; \text{the in-plane traceless part of } \mathbf{T}.
\end{equation*}
No local axes are constructed, so the operation is smooth for every bond orientation. The $m=0$ components are mixed by a dense layer and gate the $|m|=1$ and $|m|=2$ components, which are mixed channel by channel; the in-plane rotation between $+m$ and $-m$ is omitted because it would break reflection symmetry.

\paragraph{Charge and spin in \sE.} After every block, an attention over the atoms of each structure distributes the total charge $Q$ and the spin excess $M-1$ to individual atoms, and the per-atom shares are embedded back into the scalar features, as in the electronic embeddings of SpookyNet \citep{spookynet}. \sE also predicts latent atomic charges that sum exactly to $Q$ \citep{physnet} and interact through a Gaussian-screened Coulomb energy with a learned width and scale, as in latent Ewald summation \citep{les} and fourth-generation potentials \citep{4g}.

\paragraph{V1.5 Flash models.} The Flash tier of HyFF V1.5 pushes the Cartesian design to its lightest form. They have four blocks with $H=32$ scalar and $T=8$ vector and tensor channels and at most 8 edge channels: the first three blocks transport scalar, vector and tensor information, the third returning only scalars, and the fourth passes thin scalar messages over the longest cutoff. Angular information therefore travels only within 3.2\,\AA{} in \oF and 4.5\,\AA{} in \mF. The element networks are low-rank, and the radial filters depend symmetrically on the elements of both atoms. \mF uses longer cutoffs than \oF (3.5--6.0 instead of 2.6--5.0\,\AA), a switch with continuous third derivative for smooth phonon properties, and an analytical Ziegler--Biersack--Littmark (ZBL) repulsion \citep{zbl} at short distances.

\subsection{Pro models: HyFF V1.5}
\label{sec:pro}

\begin{figure}[tbp]
  \centering
  \figfile{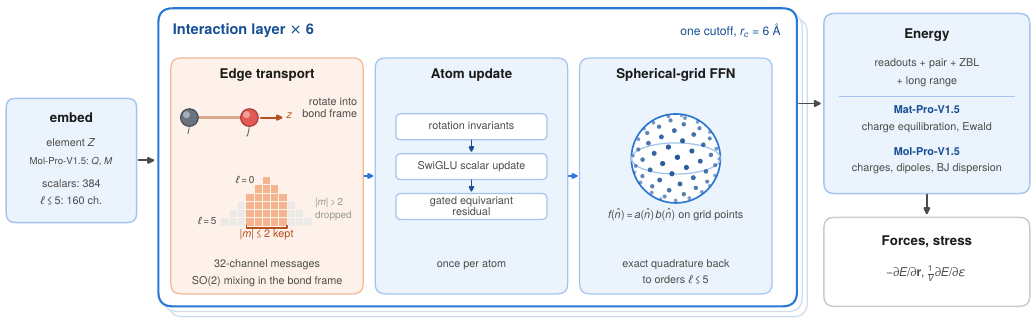}{width=\linewidth}
  \caption{\textbf{Architecture of the HyFF V1.5 Pro models} (\oP, \mP). Every atom carries 384 scalar channels and spherical-harmonic features of all orders $\ell\le5$ with 160 channels. In each of six layers with one 6\,\AA{} cutoff, edge messages are projected to 32 channels, rotated into the frame of the bond and mixed by SO(2) linear maps that keep only the azimuthal orders $|m|\le2$ (warm, once per neighbour pair); each atom is then updated from rotation invariants and by a feed-forward network evaluated on points of a spherical grid (blue, once per atom). The energy adds per-layer readouts, a pair term, ZBL repulsion and a physical long-range term.}
  \label{fig:pro_arch}
\end{figure}

The Pro tier of HyFF V1.5 consists of dense networks of 24.4M parameters with a higher angular resolution than the Cartesian models (Figure~\ref{fig:pro_arch}). Every atom carries 384 scalar channels and spherical-harmonic features of all orders $\ell\le5$ with 160 channels. Each of the six layers performs three steps.

\paragraph{Edge transport.} Each layer applies per-order RMS normalisation and per-order channel projections to compress atom features to 32 edge channels per order (injecting a linear projection of the atom scalars into $\ell=0$), gathers them to the edges, and rotates them into the frame of each bond ($\hat{\mathbf{u}}_{ij}\!\to\!\hat{\mathbf{z}}$) with exact Wigner-$D$ blocks built directly from spherical harmonics without Euler angles. In this frame only the azimuthal orders $|m|\le2$ are kept, the truncation of eSCN \citep{so2, equiformerv2}, which retains 24 of the 36 components. Receiver scalars are injected at $(\ell,m)=(0,0)$, smooth radial functions built on clamped Gaussian bases modulate each $(m,\ell,\text{channel})$ equally for $\pm m$, and SO(2)-equivariant linear maps mix orders and channels within each $m$. The messages are then rotated back to the global frame, weighted by a $C^2$ cutoff envelope and summed at the receiving atom.

\paragraph{Atom update.} Each atom forms per-order bilinear rotation invariants of its equivariant state, concatenates them with the scalars to drive a SwiGLU scalar update, and updates its equivariant channels through a residual gated by the updated scalars.

\paragraph{Spherical-grid feed-forward network.} Following the gated update, per-order linear projections map each atom's equivariant features to two branches $a$ and $b$, evaluate both on a Lebedev quadrature grid over $S^2$, form their pointwise product $f(\hat{\mathbf{n}})=a(\hat{\mathbf{n}})\,b(\hat{\mathbf{n}})$ on the grid, and project back onto real spherical harmonics of orders $\ell\le5$ by exact spherical quadrature. This delivers an exactly $\mathrm{O}(3)$-equivariant, nonlinear cross-order feed-forward update at $O(N)$ per-atom cost without Clebsch--Gordan tensor products.

\paragraph{Energy and long-range physics.} The total energy sums per-layer scalar readouts, a symmetric species-pair term, an analytical ZBL short-range repulsion and a physical long-range module. In \mP, atomic charges solved by charge equilibration interact through a batched Gaussian Ewald sum with exact analytical cell derivatives for periodic stress. In \oP, equilibrated charges and $\ell=1$ atomic dipoles interact through Gaussian-screened multipole electrostatics (tiled all-pairs for isolated molecules and smooth particle-mesh Ewald for periodic systems) together with Becke--Johnson-damped dispersion, with total charge $Q$ and spin multiplicity $M$ supplied as global inputs.

\subsection{Energy, forces and inference}
\label{sec:engine}

In all models the energy is a sum over atoms of learned readouts plus a per-element reference and pair terms. Forces are its exact negative gradient, $\mathbf{F}_i=-\partial E/\partial\mathbf{r}_i$, and periodic stresses follow from homogeneous cell strain, $\boldsymbol{\sigma}=\frac{1}{V}\partial E/\partial\boldsymbol{\varepsilon}$, so all models are conservative.

The models run on the HyFF inference engine. Message passing uses fused kernels that reduce over neighbour lists without storing per-edge tensors and have hand-written backward passes for the forces. Radial filters of the Cartesian models are read from quintic interpolation tables, and their element networks run as grouped matrix multiplications. Each force evaluation is captured as a CUDA graph, and for all models except \sD and \sE the complete MD loop, including integration and neighbour-list rebuilds, runs on the GPU for up to 1,024 steps without returning to the host. \sE can distribute the atoms of a large system over the GPUs of one node.

The V1 and Flash models compute matrix products at FP32 accuracy, on tensor cores with three-pass TF32 arithmetic where this is faster, and accumulate energies in FP64. The MD path of the Pro models computes its dense projections and grid products from FP16 tensor-core inputs with FP32 accumulation, while radial functions, Wigner rotations, long-range electrostatics, readout sums and integration stay in FP32 or FP64; this path is 1.2$\times$ faster than an FP32-accurate path, which is also available (Section~\ref{sec:precision}). All accuracy benchmarks in this report are evaluated in FP32.

\section{Molecules}
\label{sec:molecules}

\subsection{Protocol}
\label{sec:protocol}

\paragraph{Accuracy.} All molecular models are scored on the complete OMol25 validation set \citep{omol25} (Val-Comp: 2,762,021 structures, 283,298,012 atoms) in FP32 without any fitted offset. Force MAE pools all Cartesian force components. Energy MAE per atom is atom-weighted, the total-energy MAE divided by the mean of 102.57 atoms per structure, so that it compares directly with published total-energy errors; Table~\ref{tab:omol_domains} also gives the frame-weighted per-domain errors of the OMol25 paper. We evaluated all HyFF models, UMA-S-1.2 \citep{uma}, UBio-MolFM-V1.5 \citep{ubio, ubio2}, the direct and conservative OrbMol models \citep{orb, orbmol} and DPA4-Pro \citep{dpa4} on all structures ourselves. We use published Val-Comp errors for the other DPA4 models and DPA4C \citep{dpa4, dpa4c}, and the DPA4-OMol model card for the MACE-OMol-0 XL checkpoint \citep{dpa4omol_card, maceomol}.

\paragraph{Speed.} Every model simulates the same periodic system, chorismate with two sodium chloride ion pairs in water (2,586 atoms), in NVE on one exclusive NVIDIA H20, including neighbour-list work, force evaluation and integration, each in its fastest supported configuration with unmodified code. The V1 HyFF models (\sA--\sE) use 1\,fs steps with bond constraints; \oF and \oP use 0.5\,fs steps without constraints. Constraints do not favour the V1 models: without them, \sA takes 0.562\,ms and \sE 120.2\,ms per step, slightly less than the constrained times we report. DPA4 and DPA4C run in LAMMPS with KOKKOS (compressed models for DPA4C, no constraints); the other baselines run through their official Python calculators.

\subsection{Results}

\begin{table}[tbp]
\centering\small
\caption{\textbf{All 23 molecular models on the full OMol25 validation set, ordered by MD time.} Time per step for 2,586 solvated atoms on one NVIDIA H20. HyFF V1.5 models are shaded. Models on the force frontier are marked F and on the energy frontier E. $^{\dagger}$Accuracy from publications and model cards.}
\label{tab:all}
\setlength{\tabcolsep}{8pt}
\begin{tabular}{@{}l c r r r@{}}
\toprule
Model & Frontier & ms per step & Force MAE (\meVA) & Energy MAE (\meVat) \\
\midrule
\rowcolor{rowtint}HyFF \oF & F, E & \textbf{0.518} & 39.5 & 3.86 \\
HyFF V1 \sA & & 0.71 & 47.7 & 5.78 \\
DPA4C-Nano$^{\dagger}$ & & 0.72 & 107.8 & 17.32 \\
DPA4C-Mini$^{\dagger}$ & & 0.86 & 81.6 & 12.08 \\
DPA4C-Neo$^{\dagger}$ & & 0.98 & 75.1 & 10.46 \\
HyFF V1 \sB & F & 1.27 & 33.5 & 4.36 \\
DPA4C-Air$^{\dagger}$ & & 1.39 & 69.3 & 9.03 \\
DPA4C-Plus$^{\dagger}$ & & 2.17 & 60.0 & 7.09 \\
HyFF V1 \sC & F, E & 4.04 & 16.5 & 1.36 \\
DPA4-Nano$^{\dagger}$ & & 13.9 & 33.7 & 3.39 \\
DPA4-Mini$^{\dagger}$ & & 28.3 & 21.8 & 2.10 \\
HyFF V1 \sD & F, E & 29.5 & 7.65 & 0.620 \\
DPA4-Neo$^{\dagger}$ & & 71.3 & 14.4 & 1.23 \\
\rowcolor{rowtint}HyFF \oP & F, E & 77.0 & \textbf{4.57} & \textbf{0.357} \\
HyFF V1 \sE & & 123 & 5.79 & 0.364 \\
UBio-MolFM-V1.5 & & 145 & 11.5 & -- \\
DPA4-Air$^{\dagger}$ & & 168 & 8.20 & 0.613 \\
OrbMol (direct) & & 230 & 13.0 & 0.728 \\
DPA4-Plus$^{\dagger}$ & & 379 & 6.33 & 0.507 \\
MACE-OMol-0$^{\dagger}$ & & 386 & 10.9 & 1.93 \\
OrbMol (conservative) & & 439 & 13.4 & 0.676 \\
UMA-S-1.2 & & 860 & 7.55 & 0.428 \\
DPA4-Pro & & 1,190 & 4.96 & 0.380 \\
\bottomrule
\end{tabular}
\end{table}

Figure~\ref{fig:hero} and Table~\ref{tab:all} place the seven molecular HyFF models, five from V1 and two from V1.5, among 16 baselines. Every model on the force frontier and every model on the energy frontier is a HyFF model, and no model at any cost is more accurate than \oP.
\begin{itemize}
  \item \textbf{Fast regime.} The fastest baselines are the single-layer DPA4C models \citep{dpa4c}. \oF is 1.4$\times$ faster than DPA4C-Nano at 2.7$\times$ lower force error and 4.5$\times$ lower energy error, and runs 83\,ns per day at 0.5\,fs. \sB matches the force error of DPA4-Nano at 11$\times$ lower cost, and \sC is 7.0$\times$ faster than DPA4-Mini at 24\% lower force error and 35\% lower energy error.
  \item \textbf{Intermediate regime.} \sD reaches the force error of UMA-S-1.2 (7.65 vs.\ 7.55\,\meVA, with identical medians of 3.58\,\meVA) at 29$\times$ lower cost. It is 5.7$\times$ faster than DPA4-Air, 13$\times$ faster than MACE-OMol-0 and 15$\times$ faster than conservative OrbMol, each at lower force error.
  \item \textbf{Accurate regime.} \oP reaches 4.57\,\meVA force MAE and 0.357\,\meVat energy MAE, 8\% and 6\% below DPA4-Pro, the most accurate baseline, at 15.5$\times$ its speed. Compared with \sE, the largest V1 model, \oP has 21\% lower force error and slightly lower energy error with 50$\times$ fewer parameters, and runs 1.6$\times$ faster.
\end{itemize}

Table~\ref{tab:omol_domains} breaks the accuracy of the two most accurate HyFF models down by OMol25 domain, using the frame-weighted convention of the OMol25 paper. \oP lowers the force error relative to \sE in every domain, by 16--32\%, and the overall energy error by 7\%; \sE keeps a small energy advantage on biomolecules and metal complexes. Both models have lower energy errors than UMA-L in every domain.

\begin{table}[tbp]
\centering\small
\caption{\textbf{OMol25 validation errors by domain} (frame-weighted energy MAE in \meVat, cf.\ atom-weighted energy MAE in Table~\ref{tab:all}; force MAE in \meVA). UMA-L values are published \citep{omol25, uma}.}
\label{tab:omol_domains}
\setlength{\tabcolsep}{6pt}
\begin{tabular}{@{}l r rr rr rr@{}}
\toprule
& & \multicolumn{2}{c}{\sE (1.2B)} & \multicolumn{2}{c}{\oP (24.4M)} & \multicolumn{2}{c@{}}{UMA-L} \\
\cmidrule(lr){3-4}\cmidrule(lr){5-6}\cmidrule(l){7-8}
Domain & Structures & Energy & Force & Energy & Force & Energy & Force \\
\midrule
Biomolecules & 608k & \textbf{0.198} & 2.98 & 0.211 & \textbf{2.15} & 0.33 & 2.90 \\
Electrolytes & 1.70M & 0.555 & 5.53 & \textbf{0.475} & \textbf{4.36} & 1.13 & 4.52 \\
Metal complexes & 193k & \textbf{1.870} & 23.59 & 1.963 & \textbf{19.88} & 3.35 & 24.85 \\
Neutral organics & 28k & 0.591 & 7.74 & \textbf{0.422} & 5.29 & 0.65 & \textbf{5.02} \\
Reactivity & 224k & 1.362 & 16.23 & \textbf{1.325} & \textbf{13.53} & -- & -- \\
\midrule
\rowcolor{rowtint}\textbf{All} & 2.76M & 0.633 & 5.79 & \textbf{0.588} & \textbf{4.57} & 2.39 & 5.83 \\
\bottomrule
\end{tabular}
\end{table}

\section{Materials}
\label{sec:materials}

The materials models are new in HyFF V1.5. \mF and \mP are trained on OMat24 \citep{omat24}, MPtrj \citep{chgnet}, sAlex \citep{alexandria} and the PBE recalculation \citep{mdr_phonon_pbe} of the MDR phonon database \citep{mdr_phonon}. Their OMat24-only pretrained checkpoints (\texttt{mat-flash-omat} and \texttt{mat-pro-omat}) are released alongside them and documented in Appendix~\ref{app:omat}.

Prior work on phonon fine-tuning showed that matching model energy Hessians to DFT force constants improves phonon predictions \citep{koker2026pft}.

\subsection{Matbench Discovery}
\label{sec:matbench}

Matbench Discovery \citep{matbench_discovery, kappa_bench} relaxes all 256,963 WBM crystals, classifies their thermodynamic stability over 215,488 unique prototypes, and computes the 300\,K lattice thermal conductivity $\kappa$ of 103 PhononDB crystals. We relax with FIRE and the ASE \texttt{FrechetCellFilter} ($f_{\max}=0.02$\,eV/\AA, at most 500 steps) and compute $\kappa$ with \texttt{phono3py} \citep{phono3py} and 0.03\,\AA{} displacements, all in FP32. The combined performance score is $\mathrm{CPS}=0.5\,\mathrm{F1}+0.1\,\mathrm{AUC}_{\mathrm{RMSD}}+0.4\,(1-\kappa_{\mathrm{SRME}}/2)$. Speed is the time per MD step for a 2,048-atom silicon supercell (Si-2048) and a 2,160-atom quaternary La--As--Ir--H crystal (Quat-2160) on one H20.

Both \mP and \mF are live on the \href{https://matbench-discovery.materialsproject.org/}{Matbench Discovery leaderboard}, scored with the official evaluation pipeline. As declared in our model cards, WBM and PhononDB results informed checkpoint selection; before phonon fine-tuning, the 9,958-material MDR phonon PBE dataset was filtered to 7,431 training materials by removing all 180 entries sharing a reduced formula with $\kappa$-103 (zero mp-id, formula or same-element structure overlap), a 5\% held-out validation split (489), 49 materials with more than 192 atoms, 13 exact WBM unique-prototype matches and 1,796 unstable or $\Gamma$-imaginary structures.

\begin{figure}[tbp]
  \centering
  \figfile{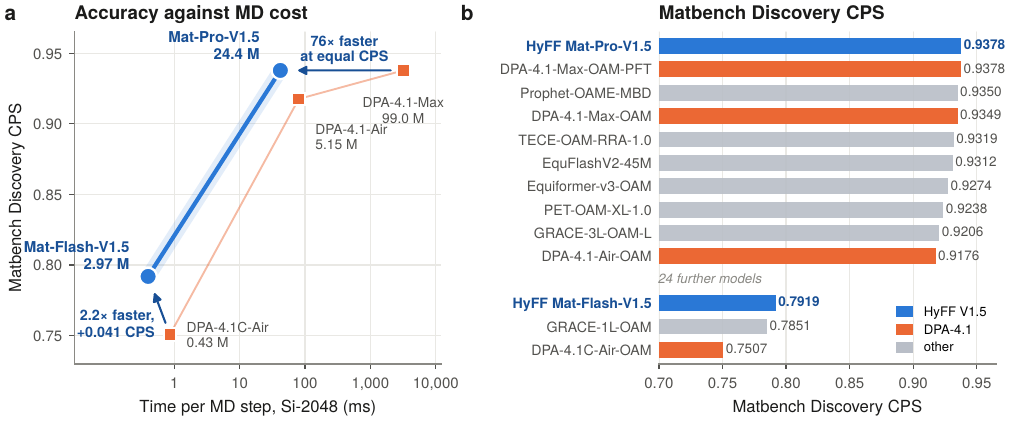}{width=\linewidth}
  \caption{\textbf{HyFF V1.5 materials models on Matbench Discovery.} (a)~CPS against the time per MD step for Si-2048 on one NVIDIA H20, for HyFF and the DPA-4.1 family (parameter counts below the names). DPA-4.1-Max is timed in its fastest (TF32) configuration. (b)~The ten highest-scoring active models on the Matbench Discovery leaderboard and the fast tier around \mF (published leaderboard CPS, computed from the rounded model-card metrics).}
  \label{fig:materials}
\end{figure}

Figure~\ref{fig:materials} and Table~\ref{tab:materials} compare the two models with the DPA-4.1 family on the leaderboard.
\begin{itemize}
  \item \textbf{\mP} reaches F1 = 0.941 for stability classification, a formation-energy MAE of 16\,\meVat, RMSD AUC = 0.833, $\kappa_{\mathrm{SRME}}=0.0800$ with no failed crystals, and CPS = 0.93778, ranking first overall on the leaderboard as of 3~December~2026 (essentially on par with DPA-4.1-Max-OAM-PFT at 0.93776). It runs Si-2048 in 42.0\,ms per step, 76$\times$ faster than DPA-4.1-Max in its fastest configuration (3,183\,ms with TF32) and 68$\times$ faster when both run with FP32-accurate arithmetic (52.2 vs.\ 3,538\,ms); on the leaderboard's 17-system DynaMat MD benchmark (strict FP32), \mP finishes in 4.69\,h on H20 versus 61.3\,h for DPA-4.1-Max-OAM-PFT (13$\times$ faster). It is also 1.9$\times$ faster on Si-2048 than the 5.15M-parameter DPA-4.1-Air at 0.020 higher CPS.
  \item \textbf{\mF} reaches F1 = 0.843, an MAE of 28\,\meVat, RMSD AUC = 0.731, $\kappa_{\mathrm{SRME}}=0.514$ and CPS = 0.79190 with 2.97M parameters. It runs Si-2048 in 0.398\,ms per step (108\,ns per day at 0.5\,fs), 2.2$\times$ faster than DPA-4.1C-Air at 0.041 higher CPS, and completes the leaderboard's 17-system DynaMat MD benchmark in 39.9\,min (2,396\,s) in strict FP32 on H20---the fastest MD runtime on the leaderboard as of 3~December~2026.
\end{itemize}

\begin{table}[tbp]
\centering\small
\caption{\textbf{Matbench Discovery leaderboard metrics and MD time on one NVIDIA H20.} F1 and MAE (formation energy) over unique WBM prototypes; CPS from the rounded model-card metrics on the Matbench Discovery leaderboard. Single-GPU MD times on Si-2048 and Quat-2160 are our measurements on the same structures on one NVIDIA H20.}
\label{tab:materials}
\setlength{\tabcolsep}{4.2pt}\footnotesize
\begin{tabular}{@{}l r r r r r r r r@{}}
\toprule
Model & Params & F1 & \makecell[r]{MAE\\ (\meVat)} & \makecell[r]{RMSD\\ AUC} & \makecell[r]{$\kappa$\\ SRME} & CPS & \makecell[r]{Si-2048\\ (ms/step)} & \makecell[r]{Quat-2160\\ (ms/step)} \\
\midrule
\rowcolor{rowtint}HyFF \mP & 24.4\,M & 0.941 & 16 & 0.833 & 0.0800 & \textbf{0.93778} & \textbf{42.0} & \textbf{50.1} \\
DPA-4.1-Max-OAM-PFT & 99.0\,M & 0.941 & 16 & 0.834 & 0.0806 & 0.93776 & 3,183$^{\ddagger}$ & 3,989$^{\ddagger}$ \\
DPA-4.1-Air-OAM & 5.15\,M & 0.927 & 18 & 0.813 & 0.1363 & 0.91757 & 80.3 & 97.8 \\
\midrule
\rowcolor{rowtint}HyFF \mF & 2.97\,M & 0.843 & 28 & 0.731 & 0.5135 & \textbf{0.79190} & \textbf{0.398} & \textbf{0.516} \\
DPA-4.1C-Air-OAM & 0.43\,M & 0.803 & 34 & 0.722 & 0.6147 & 0.75071 & 0.859 & 1.229 \\
\bottomrule
\end{tabular}
\par\smallskip\raggedright\footnotesize
$^{\ddagger}$TF32; with FP32, 3,538 and 4,406\,ms (\mP with FP32-accurate arithmetic: 52.2 and 61.7\,ms).
\end{table}

\subsection{Crystal mechanics}

\begin{figure}[tbp]
  \centering
  \figfile{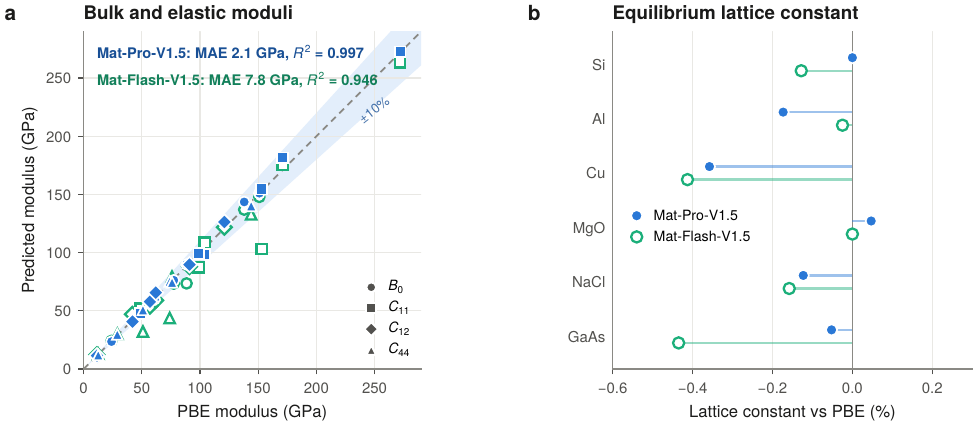}{width=\linewidth}
  \caption{\textbf{Zero-shot crystal mechanics against PBE DFT} for Si, Al, Cu, MgO, NaCl and GaAs. (a)~Bulk modulus $B_0$ and elastic constants $C_{11}$, $C_{12}$, $C_{44}$ predicted by \mP (filled) and \mF (open); the shaded band marks $\pm10\%$. (b)~Deviation of the equilibrium lattice constant from PBE.}
  \label{fig:crystals}
\end{figure}

Analytical stresses agree with central finite differences on sheared, rattled silicon to $7\times10^{-6}$\,eV/\AA$^3$ (0.001\,GPa) for \mP and $1.4\times10^{-5}$\,eV/\AA$^3$ for \mF. We used them to compute, without any fitting, the equilibrium lattice constants, Birch--Murnaghan bulk moduli \citep{birch} and cubic elastic constants of six crystals---Si, Al, Cu, MgO, NaCl and GaAs---and compare them with PBE DFT (Figure~\ref{fig:crystals}; values in Table~\ref{tab:crystals}). \mP reproduces all 24 moduli with an MAE of 2.07\,GPa ($R^2=0.997$) and the lattice constants within 0.4\%. \mF stays within 0.44\% on the lattice constants with an MAE of 7.8\,GPa on the moduli; its largest errors are in the elastic constants of covalent Si and GaAs. Both models also give smooth, repulsive homonuclear dimer curves for all 92 elements from H to U.

\section{Reliability and scale}
\label{sec:md}

\subsection{Energy conservation}

Table~\ref{tab:nve} gives the drift of the total energy in NVE simulations. With bond constraints at 1\,fs, the V1 models drift by less than 0.035\,\drift over 100\,ps runs of a 19,366-atom protein complex. Without constraints at 0.5\,fs, the drift of the V1.5 models lies between $-2.3$ and $+0.02$\,\drift. It is largest in systems with hydrogen and an order of magnitude smaller or absent in silicon, consistent with the time-step error of fast X--H vibrations: \sA on flexible water at the same 0.5\,fs step drifts by $-2.8$\,\drift, and its drift falls to $-0.7$\,\drift at 0.25\,fs, with the square of the time step as expected for velocity Verlet.

\begin{table}[tbp]
\centering\small
\caption{\textbf{Total-energy drift in NVE simulations on one NVIDIA H20}, from a linear fit. Water-2586 is the 2,586-atom system of Section~\ref{sec:protocol} after relaxation. Ranges are over independent runs.}
\label{tab:nve}
\setlength{\tabcolsep}{6pt}
\begin{tabular}{@{}l l r l r@{}}
\toprule
Model & System & Atoms & Length & Drift (\drift) \\
\midrule
\multicolumn{5}{@{}l}{\textit{HyFF V1: 1\,fs, bond constraints}} \\
\sA & streptavidin--biotin & 19,366 & 10 $\times$ 100\,ps & $-0.023$ to $+0.032$ \\
\sB & streptavidin--biotin & 19,366 & 3 $\times$ 100\,ps & $-0.014$ to $+0.020$ \\
\sC & streptavidin--biotin & 19,366 & 3 $\times$ 100\,ps & $|d|\le0.011$ \\
\multicolumn{5}{@{}l}{\rule{0pt}{2.6ex}\textit{HyFF V1.5: 0.5\,fs, no constraints}} \\
\rowcolor{rowtint}\oF & Water-2586 & 2,586 & 10\,ps & $-2.08$ \\
\rowcolor{rowtint}\oP & Water-2586 & 2,586 & 3\,ps & $-1.19$ \\
\rowcolor{rowtint}\mF & Si-2048 & 2,048 & 10\,ps & $+0.02$ \\
\rowcolor{rowtint}\mF & Quat-2160 & 2,160 & 10\,ps & $-2.00$ \\
\rowcolor{rowtint}\mP & Si-2048 & 2,048 & 3\,ps & $-0.35$ \\
\rowcolor{rowtint}\mP & Quat-2160 & 2,160 & 3\,ps & $-2.30$ \\
\sA (V1, reference) & 306 flexible waters & 918 & 20\,ps & $-2.8$ \\
\bottomrule
\end{tabular}
\end{table}

\subsection{Reduced precision in Pro MD}
\label{sec:precision}

Table~\ref{tab:fp16} compares the default FP16-input MD path of the V1.5 Pro models with FP32 arithmetic. Liquid-water structure, crystal equations of state and elastic constants, harmonic phonon frequencies and molecular errors change by much less than the errors of the models themselves. Finite-difference third-order force constants, which divide force differences by the square of a 0.03\,\AA{} displacement, do amplify the FP16 rounding; single-point evaluation, structure relaxation and phonon workflows therefore run in FP32 by default, and the FP16 path is used only for MD. Where MD needs FP32-accurate arithmetic, the Pro models take 52.2, 61.7 and 93.7\,ms per step on Si-2048, Quat-2160 and Water-2586, instead of 42.0, 50.1 and 77.0\,ms.

\begin{table}[tbp]
\centering\small
\caption{\textbf{Effect of FP16 tensor-core inputs (FP32 accumulation) in the Pro MD path}, compared with FP32 arithmetic.}
\label{tab:fp16}
\setlength{\tabcolsep}{6pt}\footnotesize
\begin{tabular}{@{}l l@{}}
\toprule
Property & FP32 $\rightarrow$ FP16 inputs \\
\midrule
Water-2586 MD: RDF peak heights $g_{\mathrm{OO}}$, $g_{\mathrm{OH}}$ & 3.319 $\rightarrow$ 3.321; 43.067 $\rightarrow$ 43.049 \\
Six crystals: lattice constants; $B_0$ and $C_{ij}$ & largest change 0.0002\,\AA; moduli 0.20\,GPa on average \\
Harmonic phonon frequencies (Si, MgO, NaCl) & mean change 0.001--0.004\,THz (0.01--0.04\%) \\
OMol25 subset (400 structures): force, energy MAE & 2.670 $\rightarrow$ 2.681\,\meVA; 0.202 $\rightarrow$ 0.206\,\meVat \\
\bottomrule
\end{tabular}
\end{table}

\subsection{Large systems}

HyFF runs MD entirely on the GPU, including neighbour-list construction. At 33,426 atoms, \sA takes 3.5\,ms per step, or 25 simulated nanoseconds per day, while UMA-S-1.2 takes 10.4\,s. \sE simulates 103,440 atoms in 6.3\,s per step on one GPU; distributing the atoms over the GPUs of one node reduces this to 2.2\,s on four GPUs and 1.17\,s on eight, a 5.4-fold speed-up.

\section{Applications}
\label{sec:apps}

The simulations below show what the fast and intermediate models make practical. They were run with the HyFF V1 models; solvated systems used constrained bonds to hydrogen, rigid water and 1\,fs steps, with a stochastic velocity-rescaling thermostat \citep{bussi} at 300\,K for NVT runs.

\subsection{Aquaporin water channel in a membrane}

\begin{figure}[tbp]
  \centering
  \figfile{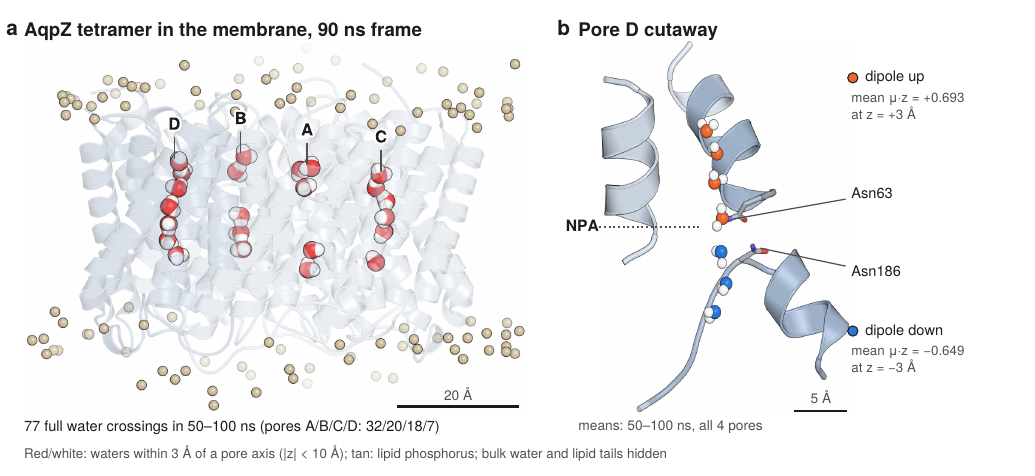}{width=\linewidth}
  \caption{\textbf{AqpZ water channel in a POPE membrane, 100\,ns of unbiased 300\,K dynamics with \sA (58,560 atoms).} Water molecules in the pores form a single file whose dipoles reverse at the NPA motif; 77 molecules crossed a pore completely between 50 and 100\,ns.}
  \label{fig:aqpz}
\end{figure}

The \textit{E.~coli} aquaporin AqpZ tetramer (PDB 1RC2) in a POPE bilayer with 9,000 water molecules (58,560 atoms) was simulated for 100\,ns with \sA without any bias (Figure~\ref{fig:aqpz}). The backbone stayed within 1.81\,\AA{} of the crystal structure, and 95.2\% of crystal $\alpha$-helical residues kept their geometry. All four pores held 6.7--7.4 water molecules arranged predominantly in single file, and the water dipoles reversed orientation at the conserved NPA motif, the hallmark of aquaporin water transport. Between 50 and 100\,ns, 77 water molecules crossed a pore completely, corresponding to a diffusive water permeability of $(0.58\pm0.08)\times10^{-14}$\,cm$^3$\,s$^{-1}$.

\subsection{Protein--ligand binding against a classical force field}

\begin{figure}[tbp]
  \centering
  \figfile{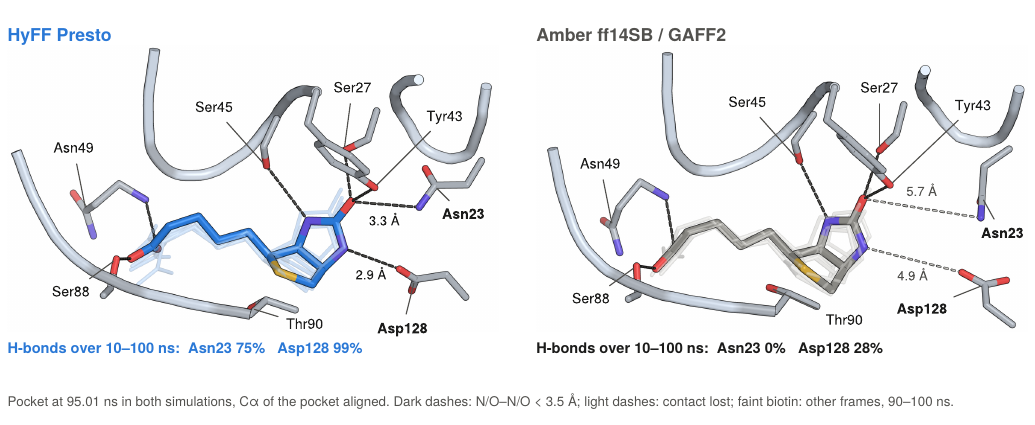}{width=0.88\linewidth}
  \caption{\textbf{Streptavidin--biotin binding pocket at the same time point (95.01\,ns) of 100\,ns simulations with \sA (left) and a classical force field (right), started from the same structure.} Biotin's closest contacts to Asn23 and Asp128 are 3.25 and 2.91\,\AA{} with \sA and 5.73 and 4.93\,\AA{} with the classical force field; over 10--100\,ns these hydrogen bonds were present 75\% and 99\% of the time with \sA, compared with 0\% and 28\%.}
  \label{fig:binding}
\end{figure}

The streptavidin--biotin complex (PDB 1STP, 19,366 atoms) was simulated for 100\,ns with \sA and with a classical force field (Amber ff14SB protein parameters \citep{ff14sb}, GAFF2 \citep{gaff, gaff2} for biotin and TIP3P water \citep{tip3p}) from the same starting structure. With \sA, biotin stayed closer to its crystal pose (0.64 versus 0.88\,\AA), and the hydrogen bonds from Asn23 and Asp128 were present 75\% and 99\% of the time, compared with 0\% and 28\% with the classical force field. In a snapshot at 95\,ns, both contacts are at hydrogen-bond distance with \sA (3.25 and 2.91\,\AA) and broken in the classical simulation (5.73 and 4.93\,\AA; Figure~\ref{fig:binding}).

\subsection{Chemical reactions}

HyFF uses no fixed bond topology, so the same models describe bond breaking and formation.

\begin{figure}[tbp]
  \centering
  \figfile{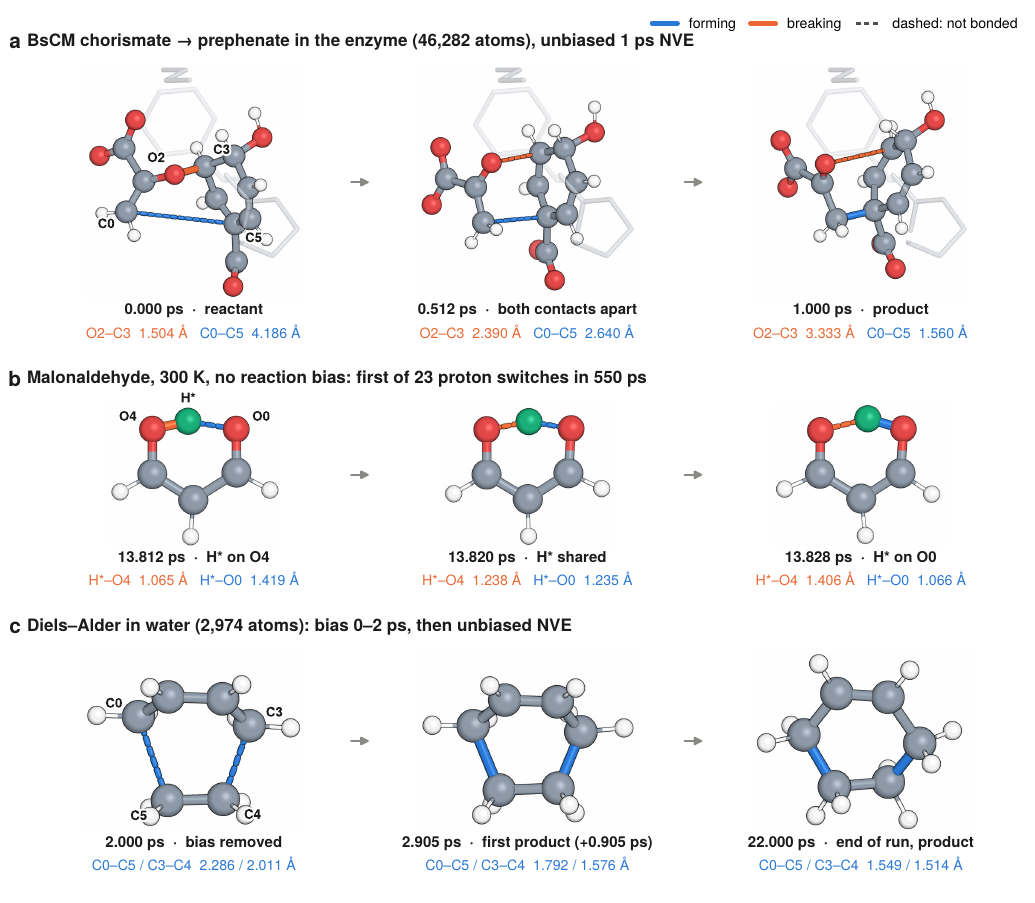}{width=0.84\linewidth}
  \caption{\textbf{Reactions with \sC.} (a)~Chorismate to prephenate inside \textit{B.~subtilis} chorismate mutase (46,282 atoms), unbiased 1\,ps NVE trajectory. (b)~Proton transfer in malonaldehyde at 300\,K. (c)~Diels--Alder cycloaddition in water after 2\,ps of steering.}
  \label{fig:reactions}
\end{figure}

\paragraph{Claisen rearrangement inside an enzyme.} In \textit{B.~subtilis} chorismate mutase with substrate and explicit water (46,282 atoms), \sC followed the conversion of chorismate to prephenate (Figure~\ref{fig:reactions}a). The initial state was generated by unbiased shooting: a structure on a steered reaction path in the enzyme was given random 300\,K velocities, and its backward-in-time branch relaxed into the reactant basin. Started from that reactant endpoint with the velocities reversed, a single unbiased 1\,ps NVE trajectory broke the C--O bond (1.50 to 3.33\,\AA) and formed the C--C bond (4.19 to 1.56\,\AA), reaching the product geometry after 0.57\,ps. The product then remained stable for 1\,ns of unbiased NVT simulation.

\paragraph{Proton transfer and cycloaddition.} In 550\,ps of unbiased 300\,K dynamics of malonaldehyde, the shared proton moved between the two oxygen atoms 23 times while the carbon--oxygen framework stayed intact (Figure~\ref{fig:reactions}b). For a Diels--Alder reaction between butadiene and ethylene in 986 explicit water molecules (2,974 atoms), the reactants were steered together for 2\,ps and released. The ring closed 0.9\,ps after release and remained closed for the remaining 19\,ps of unbiased NVE, whereas an unsteered control from identical coordinates and velocities separated without reacting (Figure~\ref{fig:reactions}c).

\FloatBarrier
\section{Availability}

HyFF is open source under the Apache-2.0 license. The code, documentation and this report are in the \texttt{AI4Science/hyff} directory of \url{https://github.com/Tencent-Hunyuan/Hyra-results}, and the weights of all eleven released models (the nine primary models plus the two OMat24-pretrained checkpoints) are assets of the \texttt{hyff-v0.2.0} release of that repository, which the package downloads and checks on first use; the README there gives the installation command. All models of HyFF V1 and V1.5 are distributed through this \texttt{hyff} Python package (version 1.5.0). In the package, the primary V1.5 models are selected by the names \texttt{mol-flash}, \texttt{mol-pro}, \texttt{mat-flash} and \texttt{mat-pro}, and the OMat24-pretrained materials checkpoints (Appendix~\ref{app:omat}) by \texttt{mat-flash-omat} and \texttt{mat-pro-omat}. It provides GPU and CPU inference with analytical stresses and virials, batched inference over many structures, NVE, NVT and NPT molecular dynamics with SHAKE/RATTLE constraints \citep{shake, rattle}, multi-GPU MD for \sE, single- and multi-GPU fine-tuning on energies, forces and stresses, an ASE calculator \citep{ase}, a TorchSim interface \citep{torchsim} and a LAMMPS driver \citep{lammps}.

\bibliographystyle{colm2024_conference}
{\small\setlength{\bibsep}{1.8pt plus 0.5pt}
\bibliography{hyff_references}
}

\clearpage
\appendix
\section{Crystal properties}

\begin{table}[htbp]
\centering\small
\caption{\textbf{Crystal equation of state and elastic constants against PBE DFT.} Equilibrium lattice constant $a_0$ (\AA), Birch--Murnaghan bulk modulus $B_0$ and cubic elastic constants $C_{11}$, $C_{12}$, $C_{44}$ (GPa). Si: diamond; Al, Cu: fcc; MgO, NaCl: rocksalt; GaAs: zincblende. Pro: \mP; Flash: \mF. The value closer to PBE is in bold.}
\label{tab:crystals}
\setlength{\tabcolsep}{2.3pt}\footnotesize
\begin{tabular}{@{}l rrr rrr rrr rrr rrr@{}}
\toprule
& \multicolumn{3}{c}{$a_0$ (\AA)} & \multicolumn{3}{c}{$B_0$ (GPa)} & \multicolumn{3}{c}{$C_{11}$ (GPa)} & \multicolumn{3}{c}{$C_{12}$ (GPa)} & \multicolumn{3}{c@{}}{$C_{44}$ (GPa)} \\
\cmidrule(lr){2-4}\cmidrule(lr){5-7}\cmidrule(lr){8-10}\cmidrule(lr){11-13}\cmidrule(l){14-16}
Crystal & Pro & Flash & PBE & Pro & Flash & PBE & Pro & Flash & PBE & Pro & Flash & PBE & Pro & Flash & PBE \\
\midrule
Si & \textbf{5.469} & 5.462 & 5.469 & \textbf{89.9} & 73.6 & 88.5 & \textbf{154.7} & 103.1 & 153.0 & \textbf{57.9} & 54.0 & 57.0 & \textbf{75.4} & 43.9 & 74.0 \\
Al & 4.033 & \textbf{4.039} & 4.040 & \textbf{76.3} & 73.4 & 77.5 & 98.7 & \textbf{108.6} & 104.0 & 65.7 & \textbf{59.0} & 62.0 & \textbf{29.9} & 30.2 & 29.0 \\
Cu & \textbf{3.622} & 3.620 & 3.635 & 143.6 & \textbf{137.0} & 138.0 & 181.5 & \textbf{175.6} & 171.0 & 126.4 & \textbf{121.9} & 121.0 & \textbf{74.5} & 79.4 & 76.0 \\
MgO & 4.256 & \textbf{4.254} & 4.254 & \textbf{151.1} & 147.9 & 151.0 & \textbf{272.6} & 263.5 & 272.0 & \textbf{89.7} & 88.0 & 91.0 & \textbf{140.3} & 133.0 & 144.0 \\
NaCl & \textbf{5.688} & 5.686 & 5.695 & 23.6 & \textbf{24.2} & 24.0 & \textbf{47.9} & 51.9 & 49.0 & \textbf{11.5} & 12.3 & 11.5 & \textbf{12.2} & \textbf{13.0} & 12.6 \\
GaAs & \textbf{5.747} & 5.725 & 5.750 & 60.1 & \textbf{61.5} & 61.0 & \textbf{99.5} & 87.4 & 99.0 & \textbf{40.7} & 47.1 & 42.0 & \textbf{51.0} & 32.2 & 51.0 \\
\bottomrule
\end{tabular}
\end{table}

\section{OMat24-pretrained materials checkpoints}
\label{app:omat}

Before multi-dataset fine-tuning on MPtrj, sAlex and the MDR phonon PBE dataset \citep{mdr_phonon_pbe}, \mF and \mP are first pretrained on OMat24 \citep{omat24}. Both Stage-1 pretrained checkpoints are released alongside the main models under the package names \texttt{mat-flash-omat} (2.97\,M parameters) and \texttt{mat-pro-omat} (24.4\,M parameters) for applications that require pure-OMat24 PBE training or a pretraining base for downstream fine-tuning. They share the architectures and single-GPU MD speeds of \mF and \mP (0.394 and 41.9\,ms per step on Si-2048 on one NVIDIA H20), using $C^2$ cutoff switching and OMat24 atomic energy references.

Tables~\ref{tab:omat_overall} and~\ref{tab:omat_splits} report their accuracy across the full OMat24 validation set (1,025,361 structures, 19,228,242 atoms, covering all 11 official sub-splits), evaluated in strict FP32 with TF32 disabled.

\begin{table}[htbp]
\centering\small
\caption{\textbf{Full OMat24 validation performance of the Stage-1 pretrained materials checkpoints} (1,025,361 structures, 19,228,242 atoms, strict FP32). Stress MAE is reported over both the full 9-component symmetric tensor (9-comp) and the 6 independent Voigt components (6-comp).}
\label{tab:omat_overall}
\setlength{\tabcolsep}{3.6pt}\footnotesize
\begin{tabular}{@{}l r r r r r r r@{}}
\toprule
Model & Params & \makecell[r]{Energy\\ (\meVat)} & \makecell[r]{Force\\ (\meVA)} & \makecell[r]{Force $L_2$\\ (\meVA)} & \makecell[r]{Force\\ cos} & \makecell[r]{Stress (meV/\AA$^3$)\\ 9-comp / 6-comp} & \makecell[r]{Stress (GPa)\\ 9-comp / 6-comp} \\
\midrule
\texttt{mat-flash-omat} & 2.97\,M & 20.55 & 97.05 & 195.48 & 0.9628 & 3.62 / 4.68 & 0.580 / 0.749 \\
\rowcolor{rowtint}\texttt{mat-pro-omat} & 24.4\,M & 12.26 & 46.06 & 92.81 & 0.9859 & 2.53 / 3.39 & 0.405 / 0.543 \\
\bottomrule
\end{tabular}
\end{table}

\begin{table}[htbp]
\centering\small
\caption{\textbf{OMat24 validation set by sub-split.} Energy MAE (\meVat), component force MAE (\meVA) and 9-component stress MAE (meV/\AA$^3$) in strict FP32 across all 11 official validation splits.}
\label{tab:omat_splits}
\setlength{\tabcolsep}{3.6pt}\footnotesize
\begin{tabular}{@{}l r rrr rrr@{}}
\toprule
& & \multicolumn{3}{c}{\texttt{mat-flash-omat} (2.97\,M)} & \multicolumn{3}{c@{}}{\texttt{mat-pro-omat} (24.4\,M)} \\
\cmidrule(lr){3-5}\cmidrule(l){6-8}
Sub-split & Structures & \makecell[r]{E\\ (\meVat)} & \makecell[r]{F\\ (\meVA)} & \makecell[r]{S\\ (meV/\AA$^3$)} & \makecell[r]{E\\ (\meVat)} & \makecell[r]{F\\ (\meVA)} & \makecell[r]{S\\ (meV/\AA$^3$)} \\
\midrule
\texttt{aimd-from-PBE-1000-npt} & 212,737 & 18.03 & 62.98 & 2.70 & 8.79 & 27.28 & 1.42 \\
\texttt{aimd-from-PBE-1000-nvt} & 205,165 & 17.45 & 64.46 & 2.75 & 8.01 & 27.69 & 1.40 \\
\texttt{aimd-from-PBE-3000-npt} & 62,130 & 12.77 & 90.61 & 1.89 & 6.33 & 43.83 & 1.16 \\
\texttt{aimd-from-PBE-3000-nvt} & 79,977 & 12.73 & 92.39 & 1.90 & 6.24 & 44.92 & 1.15 \\
\texttt{rattled-300} & 65,235 & 20.15 & 123.14 & 5.26 & 12.95 & 57.49 & 4.39 \\
\texttt{rattled-300-subsampled} & 35,579 & 19.85 & 133.14 & 4.48 & 12.52 & 62.47 & 3.53 \\
\texttt{rattled-500} & 71,522 & 20.53 & 126.91 & 5.96 & 13.44 & 60.23 & 5.10 \\
\texttt{rattled-500-subsampled} & 41,021 & 19.96 & 130.84 & 4.73 & 12.61 & 60.08 & 3.79 \\
\texttt{rattled-1000} & 117,004 & 20.47 & 129.84 & 4.87 & 13.23 & 60.80 & 3.94 \\
\texttt{rattled-1000-subsampled} & 39,785 & 19.48 & 131.73 & 4.52 & 12.09 & 60.29 & 3.57 \\
\texttt{rattled-relax} & 95,206 & 45.84 & 100.60 & 4.52 & 35.42 & 54.45 & 3.16 \\
\midrule
\rowcolor{rowtint}\textbf{All} & 1,025,361 & 20.55 & 97.05 & 3.62 & 12.26 & 46.06 & 2.53 \\
\bottomrule
\end{tabular}
\end{table}

\end{document}